\documentclass{article}
\usepackage{iclr2027_conference,times}

\usepackage{url}
\usepackage{graphicx}
\usepackage{xcolor}
\usepackage{booktabs}
\usepackage{amssymb}
\usepackage{amsmath}
\usepackage{algorithm}
\usepackage{algorithmic}
\usepackage{placeins}
\usepackage{wrapfig}

\usepackage{hyperref}
\title{Observing and Steering Affordance in VLA Hidden States for Spatial Robustness}

\iclrfinalcopy
\author{Shen Lyu \qquad Zijian Wang \qquad Yunke Wang\\
\normalfont The University of Sydney}
\hypersetup{hidelinks,pdftitle={Observing and Steering Affordance in VLA Hidden States for Spatial Robustness},pdfauthor={Shen Lyu, Zijian Wang, Yunke Wang}}

\begin{document}

\maketitle
\lhead{Preprint}

\begin{abstract}
Vision-language-action (VLA) policies achieve strong performance on manipulation benchmarks, but their success rate degrades sharply once object positions drift outside the training distribution, limiting real-world deployment.
We ask whether a VLA's internal representations already encode a high-level semantic feature that reflects task progress, and whether this feature can be observed and controlled at inference time, without retraining the policy.
We show that a linear probe trained on VLA hidden states reliably decodes an affordance cost derived from a 3D affordance cost field, and that this cost can be driven toward a target value at inference time through probe-derived activation perturbations.
A layer-wise causal analysis identifies where perturbations both lower the predicted cost and change the resulting action, guiding the intervention layers evaluated in the OOD benchmark.
We evaluate this observe-and-control approach on two recent open-source VLA backbones, OpenVLA and $\pi_{0.5}$, under a simulated closed-loop out-of-distribution benchmark built on LIBERO-Pro, in which the target object is displaced by an increasing radius from its training position.
Without modifying any policy weights, steering raises out-of-distribution task success from 16.6\% to 29.5\% on OpenVLA and from 34.5\% to 41.1\% on $\pi_{0.5}$, an average absolute improvement of nearly 10 percentage points across both backbones.
\end{abstract}

\section{Introduction}

Vision-Language-Action (VLA) models map visual inputs and natural language instructions directly to low-level robotic controls~\citep{brohan2023rt2, kim2024openvla, black2024pi_0, intelligence2025pi_}.
Despite strong in-distribution performance, these policies exhibit fragile robustness once deployed out-of-distribution (OOD)~\citep{ross2011dagger,dehaan2019causal}---most notably when the target object is spatially displaced from its training layout.
We hypothesize that this bottleneck stems from the VLA's inability to form a robust internal representation of the target object's \emph{affordance}---the actionable properties dictating where and how it can be interacted with---so that, instead of an invariant grounding of functional object regions, the policy relies on spurious spatial shortcuts that collapse under displacement, yielding erratic, goal-divergent actions~\citep{xu2026affordance,pang2025openvla,li2025confined}.

We diagnose and rectify this vulnerability by treating the VLA's intermediate hidden states as the causal mediator between perception and action, and ask two coupled questions: can this affordance be linearly \textbf{decoded} from hidden states, and, if so, can it also be \textbf{controlled}---perturbed at inference time to steer the policy's physical actions?
For decoding, we construct a continuous 3D \emph{affordance cost field} over the workspace~\citep{huang2023voxposer} and train a linear probe on the VLA's hidden states to predict the affordance cost at the robot's \emph{current end-effector position}; the probe fits this field with exceptional fidelity, showing that VLA hidden states implicitly track the end-effector--target affordance relationship.
For control, we derive an \emph{activation-steering} direction from the probe coefficients in hidden-state coordinates~\citep{turner2024activation} and inject it into the hidden states whenever the predicted cost signals an unpromising trajectory, causally redirecting the end-effector toward the target.
This training-free intervention repairs erroneous behavior in previously unviable OOD scenarios; we validate it across two architecturally distinct backbones, OpenVLA~\citep{kim2024openvla} and $\pi_{0.5}$~\citep{intelligence2025pi_}, with substantial success-rate gains and no fine-tuning.

Our main contributions are summarized as follows:
\begin{itemize}
    \item \textbf{Decodable Affordance Representations}: Spatial object affordances are linearly decodable from VLA hidden states. On OpenVLA, our probe reaches $R^2{=}0.893$ across 84{,}653 timesteps, a property that also holds on $\pi_{0.5}$.
    \item \textbf{Causal Activation Steering}: We present \emph{probe-direction bisect steering}, an inference-time intervention with adaptive trigger gating (threshold, slope, cooldown) and binary-search strength selection along a probe-derived cost-decreasing direction.
    \item \textbf{Extensive OOD Benchmarking}: Across 10 LIBERO-Object tasks under a circle-displacement protocol, diagnostic-guided steering raises aggregate success from 16.6\% to 29.5\% on OpenVLA and from 34.5\% to 41.1\% on $\pi_{0.5}$.
\end{itemize}

\section{Related Work}
\label{sec:related}

\paragraph{Vision-language-action manipulation.}
OpenVLA~\citep{kim2024openvla} predicts discrete action tokens on LIBERO~\citep{liu2023libero}, whereas $\pi_{0.5}$~\citep{intelligence2025pi_} uses a continuous flow-matching action head; OpenVLA-OFT~\citep{kim2025openvlaoft} is another continuous-action variant. We test our intervention on the architecturally distinct OpenVLA and $\pi_{0.5}$ backbones.

\paragraph{OOD robustness benchmarks.}
LIBERO-PRO~\citep{zhou2025libero} and SimplerEnv~\citep{li2024simplerenv} assess controlled layout and simulation-to-real shifts, respectively. LIBERO-Plus~\citep{fei2025liberoplus} documents VLA failures under perturbations, while INT-ACT~\citep{fang2025intact} identifies an intention--execution gap. Our circle-displacement protocol evaluates spatial robustness on LIBERO-Object.

\paragraph{Affordance representations.}
VoxPoser~\citep{huang2023voxposer} constructs 3D value maps for manipulation; ReKep~\citep{huang2024rekep} optimizes relational keypoint constraints. AFI~\citep{xu2026affordance} reranks waypoints using an externally reconstructed affordance field, while RoboPoint~\citep{yuan2024robopoint} predicts spatial affordance keypoints. We use affordance cost fields to train hidden-state probes on in-distribution rollouts, then steer activations in displaced-object scenes.

\paragraph{Probing and activation steering.}
Probes reveal linearly decodable information~\citep{belinkov2022probing}; representation engineering and contrastive activation addition steer behavior along learned directions~\citep{zou2023representation,panickssery2024steering}. Recent VLA studies also intervene on activations~\citep{turner2024activation,buurmeijer2026observing,swann2026sparse}. Our cost probe serves as both readout and steering direction, with online magnitude selection.

\paragraph{Probe-guided correction for VLAs.}
Closest concurrent methods decode target/grasp coordinates and apply post-hoc correction~\citep{park2026adaptive,zhang2026probeact}, detect failure~\citep{gu2025safe}, or rerank sampled actions using a probed value signal~\citep{zhang2026frozen}. Instead, we steer the hidden states inside the forward pass, before an action is emitted.

\section{Method}
\label{sec:method}

\begin{figure*}[t]
\centering
\includegraphics[width=0.95\textwidth]{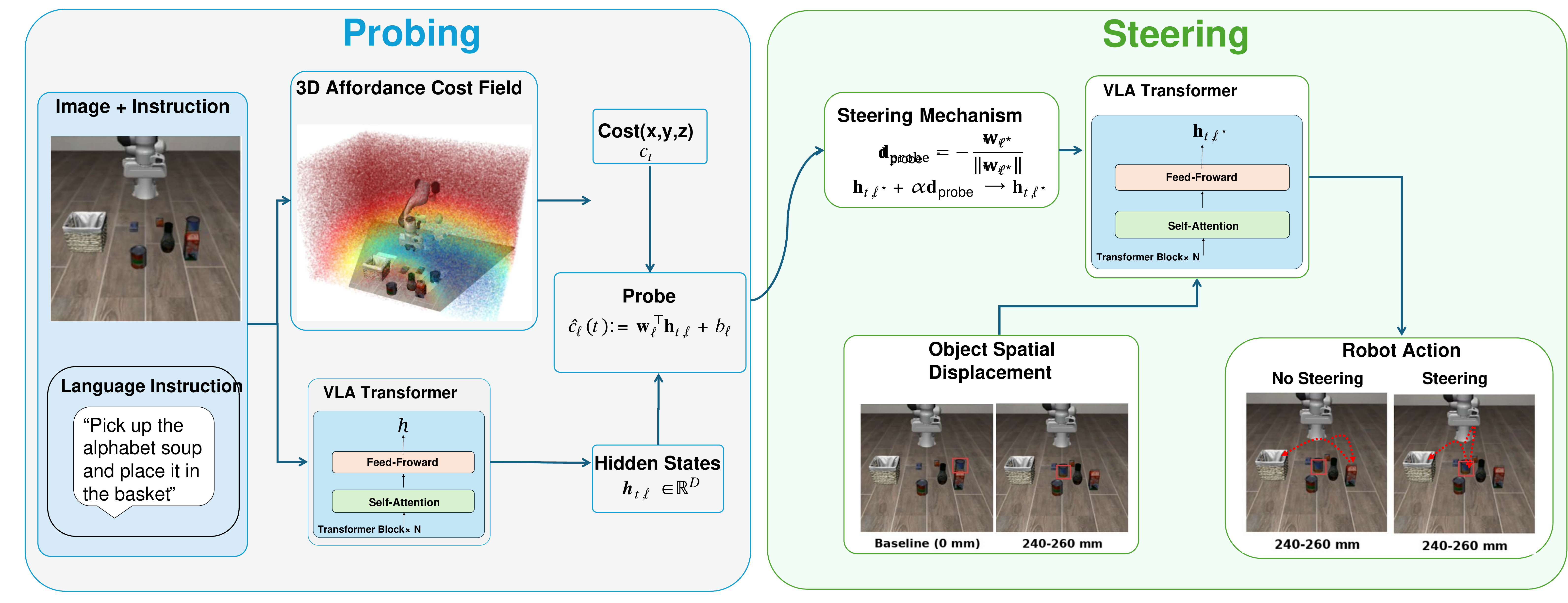}
\caption{\textbf{Observe-and-steer overview.}
\emph{Probing} (left): a linear probe decodes the end-effector's affordance cost from the VLA's hidden states, supervised by a 3D affordance cost field built from the scene.
\emph{Steering} (right): under object displacement, the probe's negative weight direction is added back into the hidden state at a selected layer to redirect the end-effector toward the target.
The base policy remains frozen throughout.}
\label{fig:pipeline}
\end{figure*}

In this section, we detail our observe-and-steer framework for VLA models. Our approach operates in two phases: an \textbf{observation} phase, in which we construct a 3D affordance cost field and train linear probes to decode its cost at the end-effector position directly from the VLA's hidden states; and a \textbf{control} phase, in which we leverage these probes to causally steer the internal representations toward lower-cost states during deployment, correcting the robot's trajectory on the fly.

\subsection{Preliminary}
\label{sec:preliminary}

A VLA policy $\pi_{\mathrm{VLA}}$, built on a pretrained transformer backbone~\citep{vaswani2017attention}, maps a task instruction $u$ and visual observation $I_t$ to a robot action $a_t$: $a_t = \pi_{\mathrm{VLA}}(I_t, u)$. Here, $t$ indexes policy inference steps, $I_t$ is the current visual observation, and $u$ remains fixed throughout the episode.
The frozen backbone has $L+1$ decoder layers indexed by $\ell \in \{0,\dots,L\}$, where $L$ denotes the terminal-layer index. At each layer, $\mathbf{h}_{t,\ell} \in \mathbb{R}^{D}$ is the hidden vector at the last prompt-token position, with hidden dimension $D$.

We hypothesize that, by jointly processing the task instruction $u$ and the current visual observation $I_t$, the VLA understands both the task goal and the scene, and that its intermediate hidden states $\mathbf{h}_{t,\ell}$ perceive the \emph{affordance} of the robot's current end-effector---i.e., how favorable its spatial position is for interacting with the target object and completing the task. Based on this, we pursue two consequences: that this affordance can be linearly \textbf{decoded} from $\mathbf{h}_{t,\ell}$, and that it can be actively \textbf{controlled} by perturbing $\mathbf{h}_{t,\ell}$ at inference time to steer $a_t$ toward lower-cost, corrective behavior---the subjects of Observability and Control below, respectively.

\subsection{Observability: Linear Affordance Probes}
\label{sec:probe}

The goal of the probe is to predict the affordance cost of the robot's current end-effector position from the VLA's hidden states $\mathbf{h}_{t,\ell}$. To this end, we first describe how to construct a 3D affordance cost field for the current task scene that provides supervised labels for probe training, and then present the probe training procedure together with the resulting experimental findings.

\subsubsection{Affordance Cost Field Construction}
\label{sec:cost}

We assign each voxel in the 3D workspace a scalar affordance cost $c \in [0,1]$, where a lower value indicates a more favorable end-effector position for the current subtask. Following~\citep{huang2023voxposer,xu2026affordance}, we construct this field in two stages: first grounding the semantic target into a 3D point cloud, then converting it into a continuous voxel-wise cost field.

Given the task instruction $u$ and the current RGB observation, a powerful vision-language model decomposes $u$ into temporally ordered sub-goals (e.g., pick $\rightarrow$ place) and extracts the target token for the active stage (e.g., the object to grasp, or the receptacle to place into). An open-vocabulary segmentation model (e.g., Grounded-SAM) then produces a 2D mask of this target; combining the mask with the depth map and camera intrinsics, we back-project the masked pixels into 3D space to obtain a target point cloud $\mathcal{P}_{\mathrm{target}}$, while the full RGB-D observation yields the scene point cloud $\mathcal{P}_{\mathrm{scene}}$. Because pick-and-place tasks change their semantic focus across stages, we build one field per stage at episode initialization (stage~1: approach the object while avoiding the receptacle; stage~2: the roles are reversed), and a lightweight online detector switches the active field when task progress advances.

We then discretize the robot workspace into a $K{\times}K{\times}K$ voxel grid, with $K$ voxels per axis, and project both point clouds onto it. Within this grid we compute two complementary subfields: a \emph{target guidance field} $V_{\mathrm{target}}$, obtained by a Euclidean distance transform to the target centroid so that cost decreases near the goal, and an \emph{obstacle avoidance field} $V_{\mathrm{obst}}$, which assigns high cost to voxels occupied by or near $\mathcal{P}_{\mathrm{scene}}$. The spatial affordance field (SAF), used here as an affordance cost field, is their weighted linear combination,
\begin{equation}
  V_{\mathrm{SAF}} = w_{\mathrm{target}}\,V_{\mathrm{target}} + w_{\mathrm{obst}}\,V_{\mathrm{obst}},
\end{equation}
with combination weights $w_{\mathrm{target}}{:}w_{\mathrm{obst}}=2{:}1$. We then apply Gaussian smoothing and normalize the field to $[0,1]$. The resulting detector-guided cost $c_t$ is the lookup of $V_{\mathrm{SAF}}$ at the current end-effector position under the active stage, and serves as the supervised label for probe training and online monitoring.

Figure~\ref{fig:cost-trajectories} visualizes the ground-truth affordance cost $c_t$ of the end-effector along successful and failed trajectories over time, for this two-stage task. On successful rollouts, $c_t$ decreases within each stage as the end-effector progresses toward the corresponding subgoal; on failed rollouts, by contrast, the cost does not converge monotonically and instead exhibits oscillations---confirming that $c_t$ tracks genuine task progress and is a meaningful supervised target for the probe trained next.

\subsubsection{Probe Training}
For each backbone (OpenVLA and $\pi_{0.5}$), the probe dataset comprises 500 in-distribution trajectories (50 per task) from the 10-task LIBERO-Object suite~\citep{liu2023libero}. At each recorded timestep, we pair the layer-wise hidden states with the end-effector affordance cost. We split the data into training and validation sets by complete trajectory, so that no trajectory contributes timesteps to both sets. Each layer's training set contains $N$ timestep samples indexed by $j$:
\begin{equation}
  \mathcal{D}_\ell = \big\{(\mathbf{h}_{\ell}^{(j)},\, c^{(j)})\big\}_{j=1}^N.
\end{equation}

For each layer $\ell$, we standardize hidden features as $\mathbf{z}_{t,\ell}=(\mathbf{h}_{t,\ell}-\boldsymbol{\mu}_\ell)\oslash\boldsymbol{\sigma}_\ell$, where $\boldsymbol{\mu}_\ell$ and $\boldsymbol{\sigma}_\ell$ are the per-feature training mean and standard deviation, and $\oslash$ denotes element-wise division. In the original hidden-state coordinates, the fitted probe takes the form shown in Figure~\ref{fig:pipeline}:
\begin{equation}
  \hat{c}_\ell(t) := \mathbf{w}_\ell^\top \mathbf{h}_{t,\ell} + b_\ell,
  \label{eq:probe}
\end{equation}
with coefficients obtained by fitting ridge regression on standardized samples,
\begin{equation}
  (\widetilde{\mathbf{w}}_\ell, \widetilde{b}_\ell) = \mathop{\mathrm{arg\,min}}_{\mathbf{v}, \beta} \sum_{j=1}^N \big(c^{(j)} - \mathbf{v}^\top \mathbf{z}_{\ell}^{(j)} - \beta\big)^2 + \lambda \|\mathbf{v}\|_2^2,
  \label{eq:probe-loss}
\end{equation}
where $\mathbf{v}$ and $\beta$ are the regression coefficients and intercept optimized during fitting, and the regularization strength $\lambda$ is selected by cross-validation on the training split. The coefficients in Eq.~\ref{eq:probe} absorb feature standardization: $\mathbf{w}_\ell=\widetilde{\mathbf{w}}_\ell\oslash\boldsymbol{\sigma}_\ell$ and $b_\ell=\widetilde{b}_\ell-\mathbf{w}_\ell^\top\boldsymbol{\mu}_\ell$. Validation scores are computed on held-out trajectories. The probes remain fixed during OOD evaluation with displaced target objects.

\begin{figure}[!htbp]
\begin{minipage}[t]{0.49\textwidth}
\vspace{0pt}
\centering
\includegraphics[width=\linewidth]{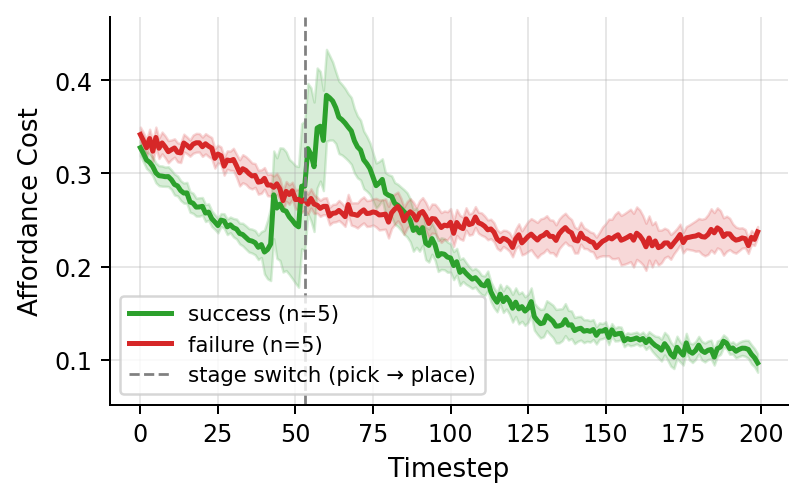}
\end{minipage}\hfill
\begin{minipage}[t]{0.49\textwidth}
\vspace{0pt}
\centering
\includegraphics[width=0.82\linewidth]{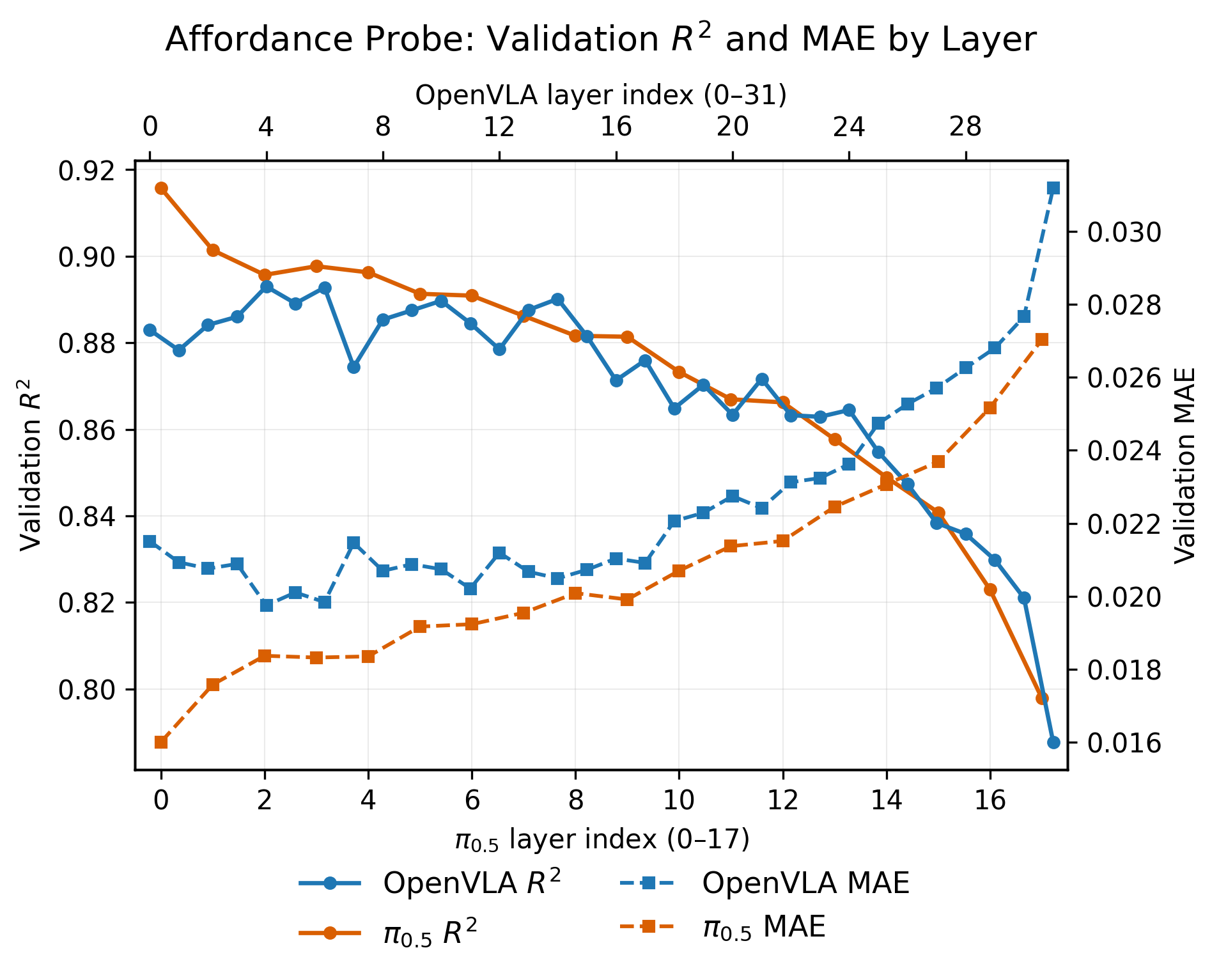}
\end{minipage}\par
\begin{minipage}[t]{0.49\textwidth}
\vspace{0pt}
\caption{Mean end-effector affordance cost $c_t$ over time for successful and failed OpenVLA rollouts from LIBERO. Successful trajectories decrease within each stage; failed ones oscillate. Gray dashed line: mean stage~1$\to$2 transition.}
\label{fig:cost-trajectories}
\end{minipage}\hfill
\begin{minipage}[t]{0.49\textwidth}
\vspace{0pt}
\caption{Validation $R^2$ (circles, left axis) and MAE (squares, right axis) of the affordance probe across decoder layers, for OpenVLA (blue, top axis) and $\pi_{0.5}$ (orange, bottom axis).}
\label{fig:probe}
\end{minipage}
\end{figure}

\paragraph{Probe Results}
Figure~\ref{fig:probe} reports the validation coefficient of determination ($R^2$) and mean absolute error (MAE) of the affordance probe at every decoder layer for both OpenVLA and $\pi_{0.5}$. The results confirm our hypothesis that affordance is linearly decodable from hidden states on both backbones, with comparable best-layer accuracy ($R^2{=}0.893$ at OpenVLA L4; $R^2{=}0.916$ at $\pi_{0.5}$ L0), though \emph{where} it is most decodable differs---OpenVLA shows a broad shallow plateau, while $\pi_{0.5}$ peaks at the first layer and decays with depth.

\subsection{Control: Probe-Direction Steering}
\label{sec:steering}

At inference time, we use the fixed probe learned from in-distribution rollouts to steer hidden states produced by displaced-object observations toward lower predicted cost.

\paragraph{Steering mechanism.}
At each eligible inference step, we modify the hidden state at a chosen intervention layer $\ell^\star$ by adding a perturbation along the direction that decreases the probe's predicted affordance cost:
\begin{equation}
  \mathbf{h}_{t,\ell^\star} \leftarrow \mathbf{h}_{t,\ell^\star} + \alpha\,\mathbf{d}_\mathrm{probe},
  \label{eq:steer}
\end{equation}
where $\alpha > 0$ is the perturbation magnitude and $\mathbf{d}_\mathrm{probe}=-\mathbf{w}_{\ell^\star}/\|\mathbf{w}_{\ell^\star}\|_2$ is the normalized negative gradient of the intervention-layer probe.
The perturbation is applied only during the prefill forward pass, at the last prompt token position.
Because the transformer continues to propagate this modification through all subsequent layers, a perturbation at an intermediate layer $\ell^\star < L$ can alter the terminal-layer representation---and thus the final action output---without requiring a separate gradient computation, connecting to the broader probe-direction steering lineage discussed in Related Work~\citep{turner2024activation,li2023iti}.

\paragraph{Intervention gating.}
Continuous steering at every step can destabilize the VLA's low-level motor control, so we intervene only when the predicted trajectory appears unpromising. Three conditions gate each intervention and are checked in sequence; the effect of these gating hyperparameters is analyzed in the Experiments section:
\begin{itemize}
  \item \textbf{Threshold ($\tau$).}
        Raw per-step predictions $\hat{c}_L(t)$ are noisy, so we track an exponential moving average (EMA) $\bar{c}_t$ with smoothing coefficient $\alpha_{\mathrm{ema}}$ and consider intervention only when $\bar{c}_t$ exceeds a threshold $\tau$. If the smoothed predicted cost is already low, the end-effector is likely progressing toward the subgoal and intervention is unnecessary.
        \begin{equation}
          \bar{c}_t = \alpha_\mathrm{ema}\,\hat{c}_L(t) + (1-\alpha_\mathrm{ema})\,\bar{c}_{t-1}.
          \label{eq:ema}
        \end{equation}
  \item \textbf{Slope ($\delta$).}
        Even when $\bar{c}_t$ is high, the policy may already be recovering. We therefore compute the change $\hat{c}_L(t) - \hat{c}_L(t-W)$ over a window of $W$ replans; if this quantity falls below $\delta$, the cost is declining fast enough that the robot is self-correcting, and we skip the intervention.
  \item \textbf{Cooldown ($\kappa$).}
        Finally, we enforce a minimum interval of $\kappa$ replans between consecutive interventions, preventing high-frequency perturbations from oscillating the action sequence and overwriting the VLA's short-horizon motor plans.
\end{itemize}

\begin{figure}[!htbp]
\centering
\includegraphics[width=0.47\textwidth,trim=0 748bp 0 0,clip]{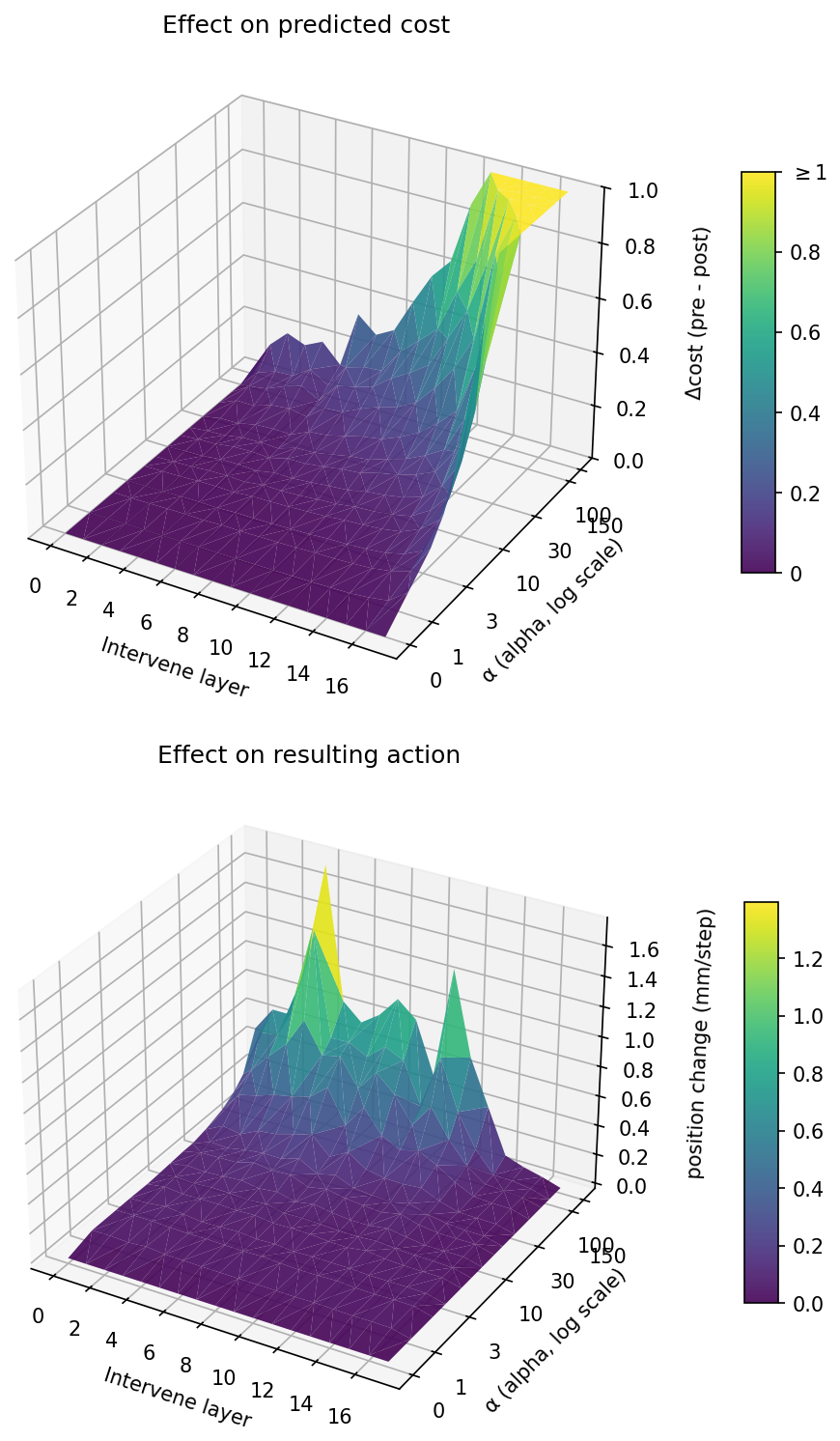}
\hfill
\includegraphics[width=0.47\textwidth,trim=0 0 0 748bp,clip]{figures/layer_rho_merged}
\caption{Intervention layer and perturbation magnitude analysis on $\pi_{0.5}$ (in-distribution, vanilla observations). Left: change in predicted cost; colorbar saturates at $\Delta\mathrm{cost}=1$. Right: resulting end-effector position change (mm/step).}
\label{fig:layer-rho-sensitivity}
\end{figure}

\paragraph{Intervention layer selection.}
The choice of $\ell^\star$ is non-trivial because an effective intervention must both lower the predicted affordance cost and change the resulting action: deep-layer perturbations tend to reduce the terminal probe cost while leaving action tokens unchanged, whereas shallow-layer perturbations alter actions without reliably reducing the probe readout. Figure~\ref{fig:layer-rho-sensitivity} reports this dissociation on $\pi_{0.5}$.
This is consistent with brief layer-wise analyses reported for other VLA steering methods: FFN-vector interventions are most effective at late or full-network depth rather than early layers~\citep{haon2025mechanistic}, and linear interventions on $\pi_{0.5}$ and OpenVLA representations weaken with depth as representation norm grows~\citep{buurmeijer2026observing}.
An offline layer--magnitude analysis jointly examines whether perturbations move the terminal-layer probe prediction toward a low-cost target $c_{\mathrm{target}}$ and induce non-trivial changes in the emitted action. This diagnostic prioritizes candidate layers for OOD evaluation. Details are given in the Appendix.

\paragraph{Strength selection.}
Having chosen the intervention layer $\ell^\star$, we still need to set the perturbation magnitude $\alpha$. Our criterion is to drive the \emph{last-layer} probe prediction toward a pre-specified low-cost target $c_{\mathrm{target}}$, obtained offline by analyzing successful trajectories (more details in the Appendix): for a candidate $\alpha$, we re-run the prefill forward pass with the perturbation injected at $\ell^\star$, read out $\hat{c}_L(\alpha)$ from the layer-$L$ probe, and search
\begin{equation}
  \alpha^\star \approx \mathop{\mathrm{arg\,min}}_{\alpha} \big|\hat{c}_L(\alpha) - c_\mathrm{target}\big|
\end{equation}
via bisection. If increasing $\alpha$ raises $\hat{c}_L$ rather than lowering it, the direction is insensitive at that step and the search is skipped. 
Figure~\ref{fig:strength-dose-response} plots this dose--response: $\hat{c}_L(\alpha)$ falls with $\alpha$ most steeply at layers near the readout---so a small $\alpha$ already reaches $c_{\mathrm{target}}$---whereas shallower layers require a much larger $\alpha$ for the same effect.

Algorithm~\ref{alg:gating} summarizes the resulting per-step online control procedure: the three gating conditions above are checked in order, and any one of them being met skips the intervention for that step; otherwise the perturbation strength $\alpha^\star$ is set by the search described above.

\begin{algorithm}[t]
\caption{Intervention Gating (per inference step)}
\label{alg:gating}
\textbf{Input:} hidden state $\mathbf{h}$, probe at $\ell^\star$, terminal-layer probe at $L$
\begin{algorithmic}[1]
\STATE $\hat{c}_L(t) \leftarrow \textsc{Probe}_{L}(\mathbf{h})$
\STATE update $\bar{c}_t$ via Eq.~\ref{eq:ema}
\IF{$\bar{c}_t \leq \tau$}
  \STATE \textbf{return} no intervention \COMMENT{threshold}
\ENDIF
\IF{$\hat{c}_L(t) - \hat{c}_L(t-W) < \delta$}
  \STATE \textbf{return} no intervention \COMMENT{slope}
\ENDIF
\IF{fewer than $\kappa$ replans since the last intervention}
  \STATE \textbf{return} no intervention \COMMENT{cooldown}
\ENDIF
\STATE $\alpha^\star \leftarrow \textsc{SelectStrength}(\hat{c}_L, c_\mathrm{target})$
\STATE Inject $\alpha^\star\,\mathbf{d}_\mathrm{probe}$ at layer $\ell^\star$ during prefill
\end{algorithmic}
\end{algorithm}

\section{Experiments}
\label{sec:experiments}

\begin{table}[!t]
\centering
\setlength{\tabcolsep}{3pt}
\small
\caption{OpenVLA OOD success (\%): steering / baseline, 20 trials per task--bin cell.}
\label{tab:main}
\resizebox{\textwidth}{!}{%
\begin{tabular}{lcccccccc c}
\toprule
& \multicolumn{8}{c}{Target displacement (mm)} & \\
\cmidrule(lr){2-9}
Task & 0--20 & 20--40 & 40--60 & 60--70 & 70--80 & 80--85 & 85--90 & 90--95 & Total \\
\midrule
Soup    & 100/60 & 75/35 & 35/10 & 20/0  & 15/0 & 15/10 & 5/0  & 5/5  & 34/15 \\
Cheese  & 75/75  & 80/55 & 45/20 & 25/0  & 15/5 & 10/0  & 5/0  & 5/0  & 32/19 \\
Salad   & 100/85 & 65/55 & 30/0  & 10/0  & 5/0  & 10/0  & 0/0  & 5/0  & 28/18 \\
BBQ     & 85/65  & 85/35 & 45/30 & 25/5  & 10/5 & 5/5   & 10/5 & 5/0  & 34/19 \\
Ketchup & 80/45  & 35/10 & 10/0  & 5/0   & 5/0  & 0/0   & 0/0  & 0/0  & 17/7  \\
Tomato  & 80/70  & 50/35 & 20/5  & 5/0   & 5/0  & 0/0   & 5/0  & 0/0  & 21/14 \\
Butter  & 100/90 & 90/55 & 65/10 & 20/0  & 15/0 & 5/0   & 0/0  & 10/0 & 38/19 \\
Milk    & 100/90 & 60/40 & 35/5  & 15/0  & 10/5 & 0/0   & 0/0  & 5/0  & 28/18 \\
Choc.   & 100/90 & 55/45 & 15/15 & 25/0  & 20/0 & 40/5  & 25/5 & 10/5 & 36/21 \\
Juice   & 100/90 & 50/30 & 30/5  & 15/5  & 5/0  & 10/5  & 5/0  & 0/0  & 27/17 \\
\midrule
\textbf{Aggregate} & \textbf{92.0/76.0} & \textbf{64.5/39.5} & \textbf{33.0/10.0} & \textbf{16.5/1.0} & \textbf{10.5/1.5} & \textbf{9.5/2.5} & \textbf{5.5/1.0} & \textbf{4.5/1.0} & \textbf{29.5/16.6} \\
\bottomrule
\end{tabular}%
}
\par\smallskip
\centering
\setlength{\tabcolsep}{3pt}
\small
\caption{$\pi_{0.5}$ OOD success (\%): steering / baseline, 20 trials per task--bin cell.}
\label{tab:pi05}
\resizebox{\textwidth}{!}{%
\begin{tabular}{lccccccc c}
\toprule
& \multicolumn{7}{c}{Target displacement (mm)} & \\
\cmidrule(lr){2-8}
Task & 140--160 & 160--180 & 180--200 & 200--220 & 220--240 & 240--260 & 260--280 & Total \\
\midrule
Soup    & 90/90  & 65/65 & 65/60 & 60/60 & 70/55 & 55/45 & 40/30 & 64/58 \\
Cheese  & 90/80  & 80/60 & 75/55 & 80/60 & 70/55 & 40/35 & 40/40 & 68/55 \\
Salad   & 45/40  & 35/35 & 35/25 & 20/15 & 15/15 & 20/15 & 0/0   & 24/21 \\
BBQ     & 85/85  & 70/65 & 55/45 & 45/45 & 35/35 & 10/10 & 0/0   & 43/41 \\
Ketchup & 40/45  & 40/30 & 20/25 & 15/5  & 10/0  & 5/0   & 0/0   & 19/15 \\
Tomato  & 70/65  & 75/60 & 65/55 & 45/45 & 45/35 & 20/5  & 5/5   & 46/39 \\
Butter  & 40/25  & 40/25 & 45/30 & 55/45 & 50/45 & 25/15 & 20/15 & 39/29 \\
Milk    & 70/65  & 75/60 & 20/15 & 10/5  & 5/0   & 5/0   & 0/0   & 26/21 \\
Choc.   & 45/45  & 35/30 & 45/40 & 30/20 & 25/20 & 20/5  & 5/5   & 29/24 \\
Juice   & 100/95 & 85/75 & 65/50 & 50/40 & 40/30 & 20/15 & 10/5  & 53/44 \\
\midrule
\textbf{Aggregate} & \textbf{68/64} & \textbf{60/50} & \textbf{49/40} & \textbf{41/34} & \textbf{36/29} & \textbf{22/14} & \textbf{12/10} & \textbf{41.1/34.5} \\
\bottomrule
\end{tabular}%
}
\end{table}

In this section, we first describe the experimental setup, then report closed-loop task success under out-of-distribution object displacement, and finally present hyperparameter analyses of the intervention gating.

\subsection{Datasets and Settings}
\label{sec:setup}

\begin{figure}[!htbp]
\begin{minipage}[t]{0.49\textwidth}
\vspace{0pt}
\centering
\includegraphics[width=\linewidth]{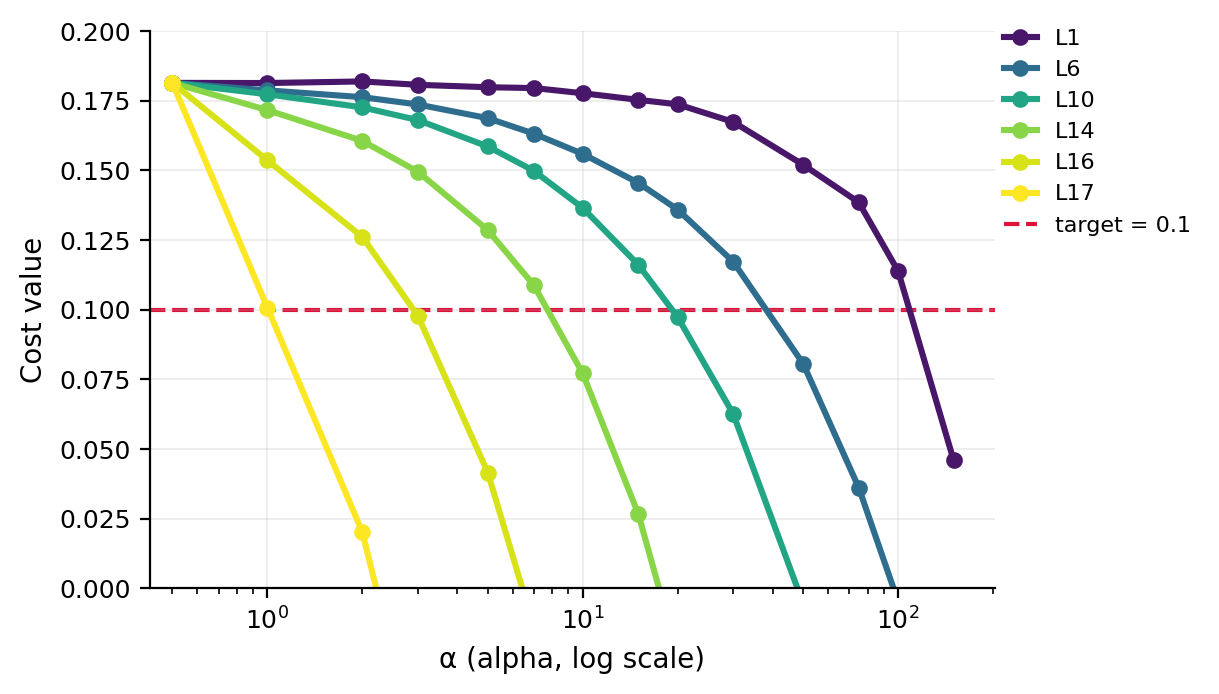}
\end{minipage}\hfill
\begin{minipage}[t]{0.49\textwidth}
\vspace{0pt}
\centering
\includegraphics[width=0.62\linewidth]{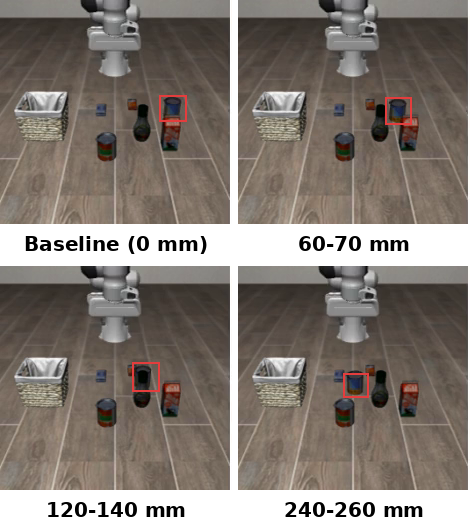}
\end{minipage}\par
\begin{minipage}[t]{0.49\textwidth}
\vspace{0pt}
\caption{Last-layer predicted cost $\hat{c}_L(\alpha)$ vs.\ intervention strength $\alpha$ (log scale) at 7 representative layers of $\pi_{0.5}$, on in-distribution observations; dashed line marks a representative target $c_\mathrm{target}{=}0.10$.}
\label{fig:strength-dose-response}
\end{minipage}\hfill
\begin{minipage}[t]{0.49\textwidth}
\vspace{0pt}
\caption{Visualization of object position perturbation in LIBERO simulation (\emph{alphabet\_soup} task, global camera view, frame at $t{=}0$); the red box marks the target object. The target soup can is displaced from its nominal position (top right) to increasingly large target displacements.}
\label{fig:ood-example}
\end{minipage}
\end{figure}

We evaluate closed-loop steering on LIBERO-Object using the fixed probes trained in Section~\ref{sec:probe}. OOD evaluation trajectories do not contribute to probe fitting. For steering, we build an OOD evaluation set whose primary shift is a displacement of the target object from its nominal training position, following the position-perturbation protocol of LIBERO-PRO~\citep{zhou2025libero} (Figure~\ref{fig:ood-example}): displacement is discretized into bins---eight spanning $0$--$95$\,mm for OpenVLA, seven spanning $140$--$280$\,mm for $\pi_{0.5}$---with $20$ randomly sampled target positions per bin, yielding $1600$ and $1400$ evaluation trajectories, respectively, across the $10$ tasks.

\paragraph{Evaluation protocol.}
For each task and displacement bin, we evaluate diagnostic-guided \emph{steering}, with strength selected online by bisection, against a frozen-VLA \emph{baseline} under identical target positions and scene layouts. An episode succeeds if it satisfies the LIBERO task-completion predicate. Each task--bin cell reports the fraction of successful episodes among 20 trials. Task-level totals pool all displacement bins, while aggregate results pool the ten tasks.

\paragraph{Implementation details.}
All experiments use OpenVLA and $\pi_{0.5}$ on NVIDIA RTX 4090D GPUs (PyTorch~2.2.0, Python~3.10, CUDA~12.1; MuJoCo~3.3.2 for simulation); no policy weights are modified in either condition, as steering is applied purely as an inference-time activation intervention on the frozen policy.

\subsection{Main Out-of-Distribution Results}
\label{sec:main-results}

\paragraph{OpenVLA.}
Table~\ref{tab:main} shows that steering raises aggregate success from 16.6\% to 29.5\% over 1{,}600 trials. At $0$--$20$\,mm, success improves from 76.0\% to 92.0\%; at intermediate offsets ($20$--$60$\,mm), baseline falls from 39.5\% to 10.0\% while steering retains 64.5\% to 33.0\%. Beyond $60$\,mm, absolute margins narrow as both conditions struggle.

\paragraph{\boldmath$\pi_{0.5}$.}
Table~\ref{tab:pi05} shows aggregate success rising from 34.5\% to 41.1\% over 1{,}400 trials. Gains peak in the middle bins ($+10$ points at $160$--$180$\,mm, $+9$ at $180$--$200$\,mm); at $260$--$280$\,mm, both conditions approach $10$\%. Task-level gains range from a few points (salad\_dressing, bbq\_sauce) to over ten (cream\_cheese, butter).

Both backbones show improvements in task-level totals across all ten tasks, despite substantial variation in baseline difficulty. The gains therefore extend across different target objects, while their magnitude remains task- and displacement-dependent. The narrowing margins at large displacements indicate that steering improves spatial robustness without eliminating the difficulty of severe distribution shifts.

\subsection{Trigger-Frequency Sensitivity}
\label{sec:pi05-results}

\begin{wrapfigure}{r}{0.60\textwidth}
\centering
\includegraphics[width=\linewidth]{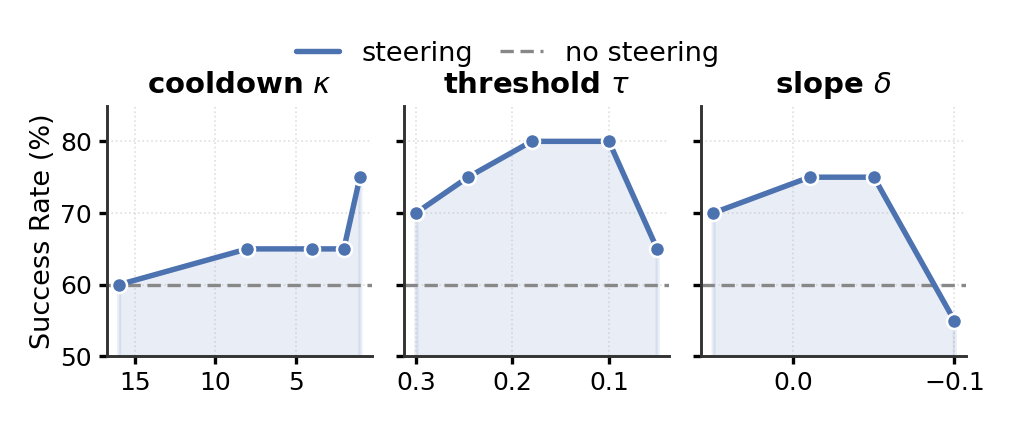}
\caption{Success rate (\%) vs.\ each trigger-frequency hyperparameter on \emph{cream\_cheese}, 160--180\,mm ($\pi_{0.5}$, layer 4; $n{=}20$ per setting). Solid: steering; dashed: no-steering baseline (60\%).}
\label{fig:hparam-sensitivity}
\end{wrapfigure}

We vary cooldown $\kappa$, EMA threshold $\tau$, and slope threshold $\delta$ on $\pi_{0.5}$ for \emph{cream\_cheese} at $160$--$180$\,mm (layer~4; Figure~\ref{fig:hparam-sensitivity}). The intervention layer and strength-related settings remain fixed.

Cooldown separates successive perturbations, while cost and slope gates target high predicted cost that is not decreasing sufficiently. Steering therefore responds to the current rollout. Success peaks at moderate intervention frequency. The $\tau$ and $\delta$ sweeps show the full non-monotonic pattern; the tested $\kappa$ range covers its rising half. These trends favor selective correction. This is a single-cell diagnostic.

\subsection{Success-Step Analysis}

\begin{figure}[!tbp]
\centering
\includegraphics[width=0.87\textwidth]{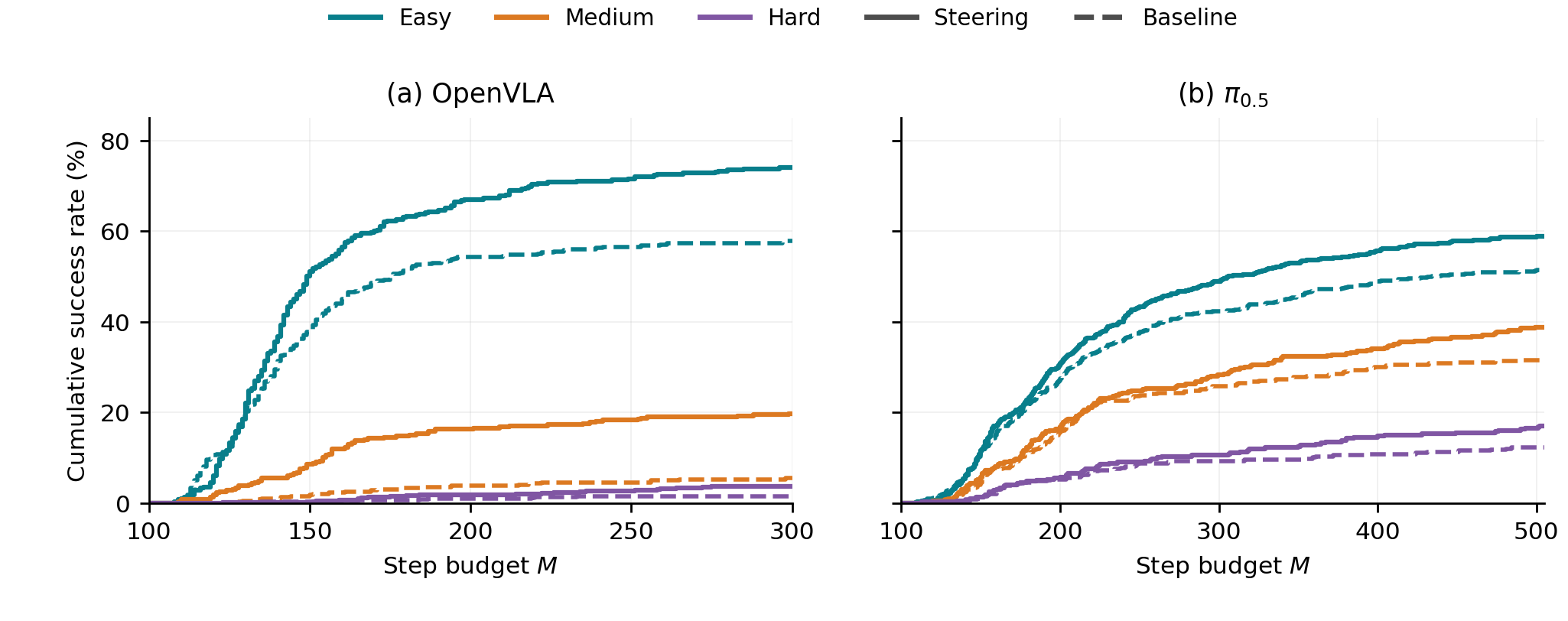}
\caption{Cumulative success rate (\%) vs.\ step budget $M$, pooled across all 10 LIBERO-Object tasks: (a) OpenVLA, easy/medium/hard $=0$--$40$/$40$--$70$/$70$--$95$\,mm ($n{=}400/400/800$); (b) $\pi_{0.5}$, $140$--$200$/$200$--$240$/$240$--$280$\,mm ($n{=}600/400/400$); $n$ denotes episodes per condition in each group. Solid: steering; dashed: baseline.}
\label{fig:success-rate-budget}
\end{figure}

Figure~\ref{fig:success-rate-budget} shows 404/1{,}600 OpenVLA steering successes by $M{=}300$ (25.3\%), versus 265/1{,}600 for baseline (16.6\%). The gain is largest in the easy and medium groups, while large displacements remain difficult. On $\pi_{0.5}$, the curves separate later across all three groups, indicating that steering continues to accumulate successful episodes as execution proceeds.

\begin{table}[H]
\centering
\small
\setlength{\tabcolsep}{8pt}
\caption{Successful-episode completion steps across tasks and bins (steering / baseline).}
\label{tab:success-steps}
\begin{tabular}{lccc}
\toprule
Backbone & Successful episodes & Mean steps & Median steps \\
\midrule
OpenVLA & 472 / 265 & 214.6 / 151.9 & 150 / 141 \\
$\pi_{0.5}$ & 576 / 483 & 233.3 / 223.3 & 204 / 199 \\
\bottomrule
\end{tabular}
\end{table}

The cumulative curves use all evaluated episodes as the denominator, whereas the completion-step statistics in Table~\ref{tab:success-steps} summarize successful episodes only. These complementary views describe how success accumulates over execution and when successful trajectories finish. Among successful episodes, steering has higher mean completion steps on both backbones, whereas the medians are closer. The two conditions succeed on different episode sets, so these conditional summaries are not an overall speed comparison. Together with the growing gaps in Figure~\ref{fig:success-rate-budget}, they are consistent with additional corrective rollouts reaching completion later in execution.

\section{Conclusion}
\label{sec:conclusion}

We propose an observe-and-steer framework that connects the interpretability of VLA hidden states with inference-time control. Our probing experiments show that end-effector affordance cost is linearly decodable across two distinct VLA backbones. Building on this finding, probe-direction steering uses the decoded signal to guide hidden-state interventions, improving closed-loop task success under object displacement without updating policy weights. The layer-wise analysis further shows that reducing predicted cost and changing actions are distinct requirements: effective steering must address both. Together, these results highlight affordance representations as a useful link between observing a policy's internal state and influencing its behavior.

Our evaluation focuses on simulated object-position shifts, and large displacements remain challenging. Extending steering beyond the grasping stage, evaluating broader distribution shifts, and validating the framework on physical robots are important directions for future work.

\FloatBarrier
\section*{AI Use Statement}
Generative AI tools were used to aid and polish the writing of this paper and for retrieval and discovery of related work.

\appendix

\section{Supplementary Material}
\subsection{Implementation Details}
\label{sec:impl}

Table~\ref{tab:hparams} lists the final gating and strength-search hyperparameters used for both backbones in the main experiments (Tables~1--2 of the main text), using the notation defined there ($\kappa$, $\tau$, $\delta$, $W$, $\alpha_{\mathrm{ema}}$ for gating; $\alpha$/bisection for strength selection; $c_{\mathrm{target}}$ and tolerance for the strength-search stopping criterion). Both backbones denote the intervention magnitude by $\alpha$, following the main text; the two backbones' $\alpha$ values are not on a shared numeric scale. Cooldown $\kappa$ and slope window $W$ are counted in simulation steps for OpenVLA (which intervenes at every step) and in replans for $\pi_{0.5}$ (one replan every 5 simulation steps).

\begin{table}[h]
\centering
\small
\caption{Final hyperparameters used in the main OOD experiments.}
\label{tab:hparams}
\begin{tabular}{lrr}
\toprule
Parameter & OpenVLA & $\pi_{0.5}$ \\
\midrule
Cooldown $\kappa$ & 5 (steps) & 1 (replan) \\
Threshold $\tau$ & 0.264 & 0.246 \\
EMA rate $\alpha_{\mathrm{ema}}$ & 0.3 & 0.3 \\
Slope $\delta$ & $-$0.01 & $-$0.01 \\
Slope window $W$ & 10 (steps) & 10 (replans) \\
Strength search range & $[0, 200]$ & $[0, 200]$ \\
Bisection iterations (max) & 6 & 6 \\
Cost target $c_{\mathrm{target}}$ & 0.1 & 0.1 \\
Tolerance band & $\pm0.01$ & $\pm0.02$ \\
Readout layer $L$ & 31 & 17 \\
Replan interval & every step & every 5 steps \\
\bottomrule
\end{tabular}
\end{table}

\paragraph{Cost-target calibration.} Let $p_q$ denote the $q$-th percentile. $\tau$ is calibrated offline from the empirical distribution of terminal-layer probe predictions on \emph{successful, unperturbed} baseline rollouts, restricted to the first 40\% of each episode (a proxy for the pre-grasp approach stage): $\tau{=}p_{75}$ of this pooled early-stage distribution, with tolerance ${=}\tfrac{1}{2}(p_{50}{-}p_{25})$. For $\pi_{0.5}$, this gives $p_{25}{\approx}0.20$, $p_{50}{\approx}0.22$, $p_{75}{\approx}0.246$, so we set $\tau{=}0.246$. For OpenVLA, applying the same procedure to $500$ in-distribution baseline rollouts ($446$ successful) gives $p_{25}{\approx}0.19$, $p_{50}{\approx}0.23$, $p_{75}{\approx}0.264$, so we set $\tau{=}0.264$.

$c_{\mathrm{target}}$ is set from a different statistic of the same successful rollouts: the terminal-layer cost \emph{at the final step}, once the task is essentially complete, rather than the early-stage window used for $\tau$. This near-completion cost is markedly lower than the early-stage distribution above and concentrates in a similar band for both backbones ($p_{25}{\approx}0.11$, median${\approx}0.12$ for $\pi_{0.5}$; $p_{25}{\approx}0.11$, median${\approx}0.13$ for OpenVLA). We set $c_{\mathrm{target}}{=}0.10$ for both backbones, at the lower edge of this shared near-completion band, so the strength-search stopping criterion targets the cost level a successful rollout actually reaches once nearly finished, rather than the roughly twice-as-large level typical of its early approach stage; by this same logic the early-stage $p_{25}$ itself (e.g.\ $0.20$ for $\pi_{0.5}$) is a poor target, and indeed produced steering pushes too weak to recover failing rollouts when tried in preliminary runs. Because this near-completion level is shared by both backbones' successful rollouts, $c_{\mathrm{target}}{=}0.1$ transfers unchanged across backbones despite their different $\tau$.

\subsection{Layer Selection Diagnostic}
\label{sec:layer-selection}

A layer is useful for steering only if perturbing it \emph{simultaneously} (a) moves the terminal-layer probe prediction $\hat{c}_L$ toward $c_{\mathrm{target}}$ and (b) induces a non-trivial change in the emitted action: layers that satisfy only (a) can drive the probe's own readout arbitrarily low without the policy moving differently, and layers that satisfy only (b) change the action without a reliable cost signal to gate on. Intervention sensitivity varies by up to two orders of magnitude with depth, so we sweep every layer across its full range of tested magnitudes $\alpha$ rather than comparing layers at one shared value, and identify which (layer, $\alpha$) combinations satisfy both conditions at once. This narrows the per-task layer search in the main experiments to a compact, backbone-specific neighborhood rather than scanning the full depth for every task. Because $\pi_{0.5}$ emits continuous flow-matched actions while OpenVLA emits discretized action tokens, the two backbones require different action-change measurements (physical end-effector displacement for $\pi_{0.5}$; a normalized-unit action difference for OpenVLA, whose 256-bin discretization means sub-bin changes read as exactly zero) and are reported separately below.

\subsubsection{\texorpdfstring{$\pi_{0.5}$}{pi 0.5}}
\begin{figure}[t]
\centering
\includegraphics[width=\columnwidth]{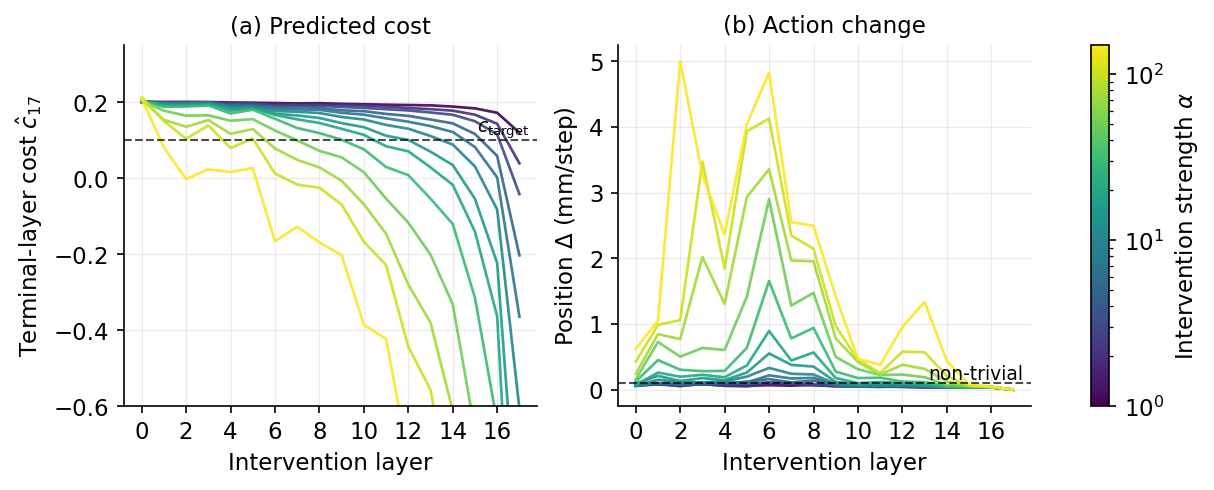}
\caption{$\pi_{0.5}$: terminal-layer cost (a) and end-effector position change (b) vs.\ intervention layer, one line per tested $\alpha$ (log-scale colorbar). Dashed lines mark $c_{\mathrm{target}}$ and the non-trivial action threshold.}
\label{fig:sweep-pi05}
\end{figure}

Figure~\ref{fig:sweep-pi05} sweeps all 18 decoder layers across the full tested magnitude grid ($\alpha\in\{0,1,2,3,5,7,10,15,20,30,50,75,100,150\}$), plotting the terminal-layer ($L{=}17$) predicted cost (a) and the resulting end-effector position change (b) against layer depth, one line per tested $\alpha$. L0 is excluded from the analysis below: it is the only layer where increasing $\alpha$ moves predicted cost in the wrong direction, so it never approaches $c_{\mathrm{target}}$. Table~\ref{tab:layer-pi05} lists, for every other layer, which grid points bring $\hat{c}_{17}$ within $0.05$ of $c_{\mathrm{target}}{=}0.1$ \emph{and} the position change to at least $0.1$\,mm/step, and how many such points exist. Qualifying points concentrate in L1--L12, with L9 and L8 satisfying the most (4 and 3 of 14 tested magnitudes, respectively); no layer beyond L12 satisfies both conditions at any tested magnitude.

\begin{table}[h]
\centering
\small
\caption{$\pi_{0.5}$: layers with at least one grid point jointly satisfying $\hat{c}_{17}\approx c_{\mathrm{target}}$ and non-trivial position change, and the $\alpha$ values at which this holds.}
\label{tab:layer-pi05}
\begin{tabular}{lll}
\toprule
Layer & Qualifying $\alpha$ & Count \\
\midrule
L9  & 15, 20, 30, 50 & 4 \\
L8  & 20, 30, 50 & 3 \\
L1  & 100, 150 & 2 \\
L2  & 75, 100 & 2 \\
L4  & 75, 100 & 2 \\
L5  & 75, 100 & 2 \\
L6  & 50, 75 & 2 \\
L7  & 30, 50 & 2 \\
L3  & 100 & 1 \\
L10 & 30 & 1 \\
L11 & 20 & 1 \\
L12 & 20 & 1 \\
\bottomrule
\end{tabular}
\end{table}

\subsubsection{OpenVLA}
\begin{figure}[t]
\centering
\includegraphics[width=\columnwidth]{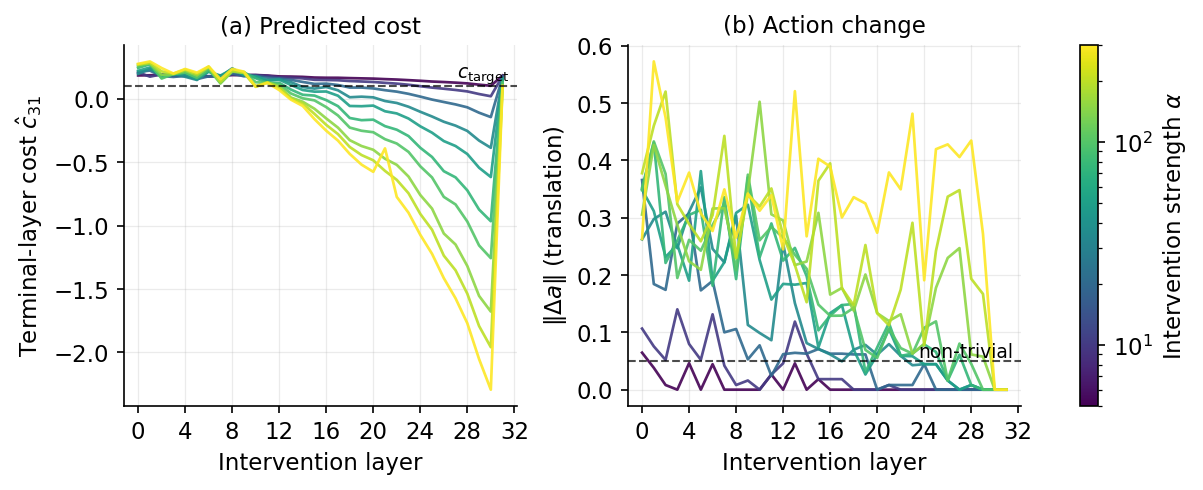}
\caption{OpenVLA: terminal-layer cost (a) and translation-channel action change (b) vs.\ intervention layer, one line per tested $\alpha$ (log-scale colorbar). Dashed lines mark $c_{\mathrm{target}}$ and the non-trivial action threshold.}
\label{fig:sweep-openvla}
\end{figure}

Figure~\ref{fig:sweep-openvla} sweeps all 32 decoder layers across a 10-point magnitude grid ($\alpha\in\{5,10,20,35,50,75,100,150,200,300\}$) on a fixed in-distribution observation (\emph{alphabet\_soup}, initial timestep), plotting the terminal-layer ($L{=}31$) predicted cost (a) and the translation-channel action change (b) against layer depth, in the same style as Figure~\ref{fig:sweep-pi05}. Table~\ref{tab:layer-openvla} lists, using the same criteria as for $\pi_{0.5}$ ($\hat{c}_{31}$ within $0.05$ of $c_{\mathrm{target}}$ and $\|\Delta a\|\geq0.05$), which layers have at least one qualifying $\alpha$. Qualifying layers span L5, L7, L10--L19, with L11 the most robust (satisfying 7 of the 10 tested magnitudes) followed by L12 (5 of 10); no layer outside this range satisfies both conditions at any tested magnitude.

\begin{table}[h]
\centering
\small
\caption{OpenVLA: layers with at least one tested $\alpha$ jointly satisfying $\hat{c}_{31}\approx c_{\mathrm{target}}$ and non-trivial action change, and how many of the 10 tested magnitudes qualify.}
\label{tab:layer-openvla}
\begin{tabular}{lll}
\toprule
Layer & Qualifying $\alpha$ & Count \\
\midrule
L11 & 35, 50, 75, 100, 150, 200, 300 & 7 \\
L12 & 75, 100, 150, 200, 300 & 5 \\
L7  & 75, 100, 150, 200 & 4 \\
L10 & 100, 150, 200, 300 & 4 \\
L13 & 35, 50, 75 & 3 \\
L14 & 20, 35, 50 & 3 \\
L15 & 20, 35, 50 & 3 \\
L16 & 20, 35, 50 & 3 \\
L5  & 35 & 1 \\
L17 & 20 & 1 \\
L18 & 20 & 1 \\
L19 & 20 & 1 \\
\bottomrule
\end{tabular}
\end{table}

\subsubsection{Discussion}
Both backbones show the same pattern: cost and action are jointly controllable across the shallower-to-mid portion of the network (L1--L12 of 18 for $\pi_{0.5}$; roughly L5--L19 of 32 for OpenVLA), while the deepest layers can drive the probe's self-reported cost arbitrarily low without a corresponding change in behavior. We use this joint diagnostic to prioritize candidate layers for the closed-loop OOD evaluation in Tables~1--2 of the main text.

\subsection{Task Suite Generation}
\label{sec:suite}

Both backbones' displacement bins (Tables~1--2 of the main text) are generated by the same procedure, applied within each backbone's own displacement range.

\paragraph{Deterministic replay.} Each LIBERO scene is fully described by a $110$-dimensional MuJoCo state snapshot (joint angles/velocities, target and receptacle position and orientation, and the position of every other object), read via \texttt{env.get\_sim\_state()}. Displacing the target to a sampled offset only edits the two coordinates of this snapshot corresponding to the target's position; \texttt{env.set\_init\_state()} then restores the edited snapshot exactly, with no other source of randomness. This makes every trial bit-exact reproducible and, in particular, guarantees that the baseline and steering conditions evaluated on the same task and bin (Evaluation protocol, main text) see \emph{identical} target positions and scene layouts---the displacement suite is generated once and both conditions replay the same stored snapshots.

\paragraph{Reachability-constrained sampling regions.} The ten LIBERO-Object tasks are split into two groups according to how far the end effector's reachable workspace allows the target to move in each direction. Five tasks (\emph{alphabet\_soup, ketchup, butter, milk, chocolate\_pudding}) are displaced within a quarter-disk, offset $(dx,dy)$ with $dx\geq0$ and $dy\geq0$ relative to the nominal position (i.e., only away from the arm and toward one lateral side); the other five (\emph{cream\_cheese, salad\_dressing, bbq\_sauce, tomato\_sauce, orange\_juice}) sit closer to the arm's reach limit in the away direction and are instead displaced within a half-disk, $dx\leq0$ with $dy\in[-r,r]$ (toward the arm, free to move laterally on either side). Displacing either group beyond its allotted angular range risks placing the target outside the arm's reachable workspace.

\paragraph{Stratified radial sampling.} Within each displacement bin $[r_{\min}, r_{\max}]$, positions are drawn by stratified sampling: the radial interval is split into $n_{\mathrm{rings}}$ rings and the (quarter- or half-) angular range into $n_{\mathrm{angles}}$ sectors, and one position is drawn uniformly at random from each of the $n_{\mathrm{rings}}\times n_{\mathrm{angles}}$ ring--sector cells. Both backbones use $n_{\mathrm{rings}}{=}2$, $n_{\mathrm{angles}}{=}10$, giving $20$ positions (and thus $20$ trials) per task per bin. OpenVLA's eight reported bins cover $0$--$95$\,mm; $\pi_{0.5}$'s seven reported bins cover $140$--$280$\,mm, a larger range consistent with it being displaced farther before failing (main text).

\paragraph{Handling placement conflicts at large displacements.} At the larger displacements used for $\pi_{0.5}$, the newly displaced target can end up too close to one of the fixed non-target objects for LIBERO's placement sampler to find a non-overlapping layout. Following the convention used by LIBERO-PRO's own extended-displacement suites, each sampled position is first attempted with the original object layout; only if that specific position triggers a placement failure do we identify the nearest conflicting non-target object and move it out of frame, retrying until the layout succeeds. The target's own position is never altered by this process, and in practice only a small minority of sampled positions require moving any object at all (the rest keep the full original layout). This does not arise for OpenVLA, whose reported displacement range stays within the region where the original layout is always feasible.

\end{document}